\documentclass[10pt,twocolumn,letterpaper]{article}

\usepackage[pagenumbers]{cvpr} 

\usepackage{graphicx}
\usepackage{amsmath,amssymb}
\usepackage{booktabs,tabularx,array}
\usepackage{colortbl}
\usepackage{multirow}
\usepackage{pifont}
\usepackage{pgfplots}
\usepackage{xspace}
\pgfplotsset{compat=1.18}
\definecolor{plotblue}{HTML}{356B91}
\definecolor{plotorange}{HTML}{BD7441}
\definecolor{oursRowBG}{HTML}{EAF2FA}
\makeatletter
\newcommand{\oursrowbackground}[1]{%
  \cellcolor{oursRowBG}%
  \g@addto@macro\CT@cell@color{%
    \def\CT@do@color{%
      \global\let\CT@do@color\relax
      \leaders\vrule\hskip#1\kern-#1}}%
}
\makeatother
\definecolor{purposeFilm}{HTML}{2957B8}
\definecolor{purposeAdvertising}{HTML}{D55A2E}
\definecolor{purposeEducation}{HTML}{35754B}
\definecolor{purposeAnimation}{HTML}{B8639E}
\definecolor{coverfull}{HTML}{31688E}
\definecolor{coverpartial}{HTML}{8DB8C8}
\definecolor{covernone}{HTML}{A9A9A9}

\newcolumntype{Y}{>{\raggedright\arraybackslash}X}

\definecolor{benchyes}{HTML}{008C95}
\definecolor{benchno}{HTML}{C62828}
\definecolor{benchfull}{HTML}{2E9D50}
\definecolor{benchpartial}{HTML}{E5B52B}
\definecolor{benchoutline}{HTML}{929AA3}
\DeclareRobustCommand{\benchdot}[2]{\tikz[baseline=-0.45ex]{\filldraw[draw=#1,fill=#2,line width=0.35pt] (0,0) circle[radius=2.4pt];}}
\DeclareRobustCommand{\benchfull}{\benchdot{benchfull}{benchfull}}
\DeclareRobustCommand{\benchpartial}{\benchdot{benchpartial}{benchpartial}}
\DeclareRobustCommand{\benchnone}{\benchdot{benchoutline}{white}}
\DeclareRobustCommand{\benchyes}{\textcolor{benchyes}{\ding{51}}}
\DeclareRobustCommand{\benchno}{\textcolor{benchno}{\ding{55}}}

\usepackage{flushend}

\definecolor{cvprblue}{rgb}{0.21,0.49,0.74}
\ifdefined\pdfsuppressptexinfo
\fi
\ifdefined\pdfinfoomitdate
\fi
\usepackage[pagebackref,breaklinks,colorlinks,allcolors=cvprblue]{hyperref}

\def\confName{CVPR}
\def\confYear{2027}

\title{Beyond Simplified Scenarios: Diagnosing Commonsense\\
Violations in Production-Oriented Video Generation}
\hypersetup{pdfcreator={},pdfproducer={},pdftitle={Beyond Simplified Scenarios: Diagnosing Commonsense Violations in Production-Oriented Video Generation},pdfauthor={Shubo Lin, Yuyang Wanyan, Shanshan Zhao, Shiyin Lu, Weiming Hu, Qing-Guo Chen, Zhao Xu, Weihua Luo, Jin Gao}}

\author{%
  Shubo Lin$^{1,2,3*}$\qquad Yuyang Wanyan$^{4*}$\qquad
  Shanshan Zhao$^{4}$\qquad Shiyin Lu$^{4}$\\
  Weiming Hu$^{1,2,3,5}$\quad Qing-Guo Chen$^{4}$\quad Zhao Xu$^{4}$\quad
  Weihua Luo$^{4}$\quad Jin Gao$^{1,2,3\dagger}$}
\newcommand{\arxivAffiliations}{%
  $^{1}$State Key Laboratory of Multimodal Artificial Intelligence Systems, CASIA\\
  $^{2}$School of Artificial Intelligence, University of Chinese Academy of Sciences\\
  $^{3}$Beijing Key Laboratory of Super Intelligent Security of Multi-Modal Information\\
  $^{4}$ATH-MaaS, Alibaba Group\qquad
  $^{5}$School of Information Science and Technology, ShanghaiTech University}

\newcommand{\projectPageURL}{https://alibabaresearch.github.io/ProVIDBench-Project_Page/}
\newcommand{\projectPageLink}{%
  \href{\projectPageURL}{\mbox{%
    \tikz[baseline=-3pt,line width=.48pt,draw=cvprblue]{%
      \draw (0,0) circle[radius=4.25pt]
            (0,0) ellipse[x radius=2pt,y radius=4.25pt]
            (-4.25pt,0) -- (4.25pt,0);%
    }\hspace{.35em}\textbf{Project Page}}}}

\makeatletter
\renewcommand{\@maketitle}{%
  \begingroup
    \centering
    {\Large\bfseries\baselineskip=16.5pt\@title\par}
    \vspace{7pt}
    {\large\@author\par}
    \vspace{4pt}
    {\small\baselineskip=10.5pt\arxivAffiliations\par}
    \vspace{3pt}
    \projectPageLink\par
  \endgroup
  \vspace{6pt}
  \par\noindent
\begin{minipage}{\textwidth}
    \centering
    \captionsetup{type=figure,skip=4pt}
    \includegraphics[width=0.95\linewidth]{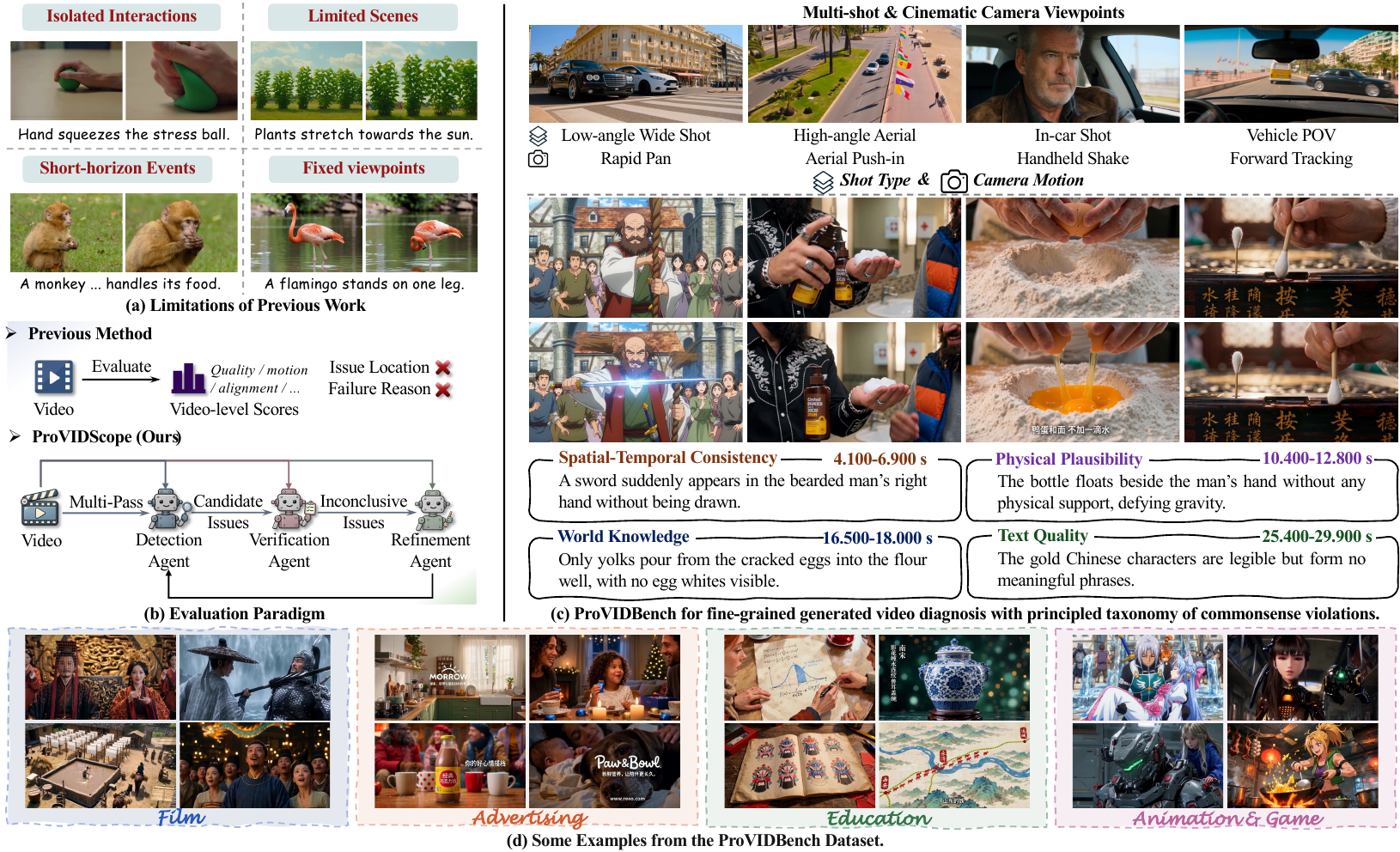}
    \caption{Overview of our \textbf{ProVIDBench}.}
    \label{fig:intro_overview}
\end{minipage}
\par
\vspace{2pt}
}
\newcommand{\shuboRestoreFlushBottom}{%
  \global\let\@textbottom\relax
  \global\let\@texttop\relax
}
\makeatother

\begin{document}
\raggedbottom
\AddToHookNext{shipout/after}{\shuboRestoreFlushBottom}
\maketitle
\addtolength{\skip\footins}{6pt}
\begingroup
  \makeatletter
  \renewcommand{\@makefntext}[1]{\noindent\@makefnmark#1}
  \makeatother
  \renewcommand{\thefootnote}{\fnsymbol{footnote}}
  \footnotetext[1]{Equal contribution.\qquad $^{\dagger}$Corresponding author.}
\endgroup
\begingroup
\patchcmd{\abstract}{\vspace*{12pt}}{\vspace*{5pt}}{}{%
  \PackageError{shubo-layout}{Unable to set the abstract heading gap}{Check the abstract macro before compiling again.}%
}
\renewcommand{\endabstract}{\par}
\begin{abstract}
As text-to-video (T2V) models advance toward production applications, existing benchmarks primarily focus on isolated actions or local interactions, leaving complex, multi-event and multi-shot scenarios underexplored.
To address this gap, we introduce \textbf{ProVIDBench}, a novel \textbf{Pro}duction-oriented benchmark for fine-grained \textbf{V}ideo \textbf{I}ssue \textbf{D}iagnosis.
ProVIDBench comprises 180 videos generated by three leading T2V models using complex, shot-structured prompts across four production domains, with over 600 human-annotated issues and their temporal intervals.
We further develop ProVIDScope, an evidence-grounded agentic framework that verifies candidate issues through neutral questions on localized clips and iteratively refines inconclusive findings.
ProVIDScope surpasses closed-source models under direct evaluation settings, achieving 78.5\% of human performance.
For efficient diagnosis, we construct ProVID-Train, a dataset comprising over 3k generated videos annotated by ProVIDScope, and use it to post-train a compact critic model. 
We further introduce Global–Local Policy Optimization, which couples trajectory-level rewards with issue-aware credit assignment. 
The resulting ProVIDCritic-9B improves over the baseline model by 25.95\% on ProVIDBench and 6.8\% on Spotlight in overall $F_1$ and $M$-score, respectively.
\end{abstract}

\endgroup

\setlength{\parskip}{3.5pt plus 1pt minus 0.5pt}
\setlength{\textfloatsep}{15pt plus 0.25pt minus 2pt}
\setlength{\dbltextfloatsep}{17pt plus 1pt minus 2pt}
\clubpenalty=10000
\widowpenalty=10000
\section{Introduction}
\label{sec:intro}

Recent advances in text-to-video (T2V) generation, such as Seedance-2.5~\cite{bytedance2026seedance25}, Wan-3.0~\cite{wan2026wan30} and MiniMax-H3~\cite{minimax2026h3}, have substantially improved visual fidelity while enabling sophisticated control over generated content. 
These modern models can follow complex prompts specifying multi-shot narratives, cross-shot constraints, camera movements, and creative visual effects~\cite{kuaishou2026kling30,wan2026wan30}.
These capabilities further expand the potential of T2V models for professional content production across film, advertising, education, animation, and gaming~\cite{kuaishou2026kling30,minimax2026h3}.
As AI-generated videos progressively move toward practical deployment, the reliability of generated content becomes increasingly critical. 

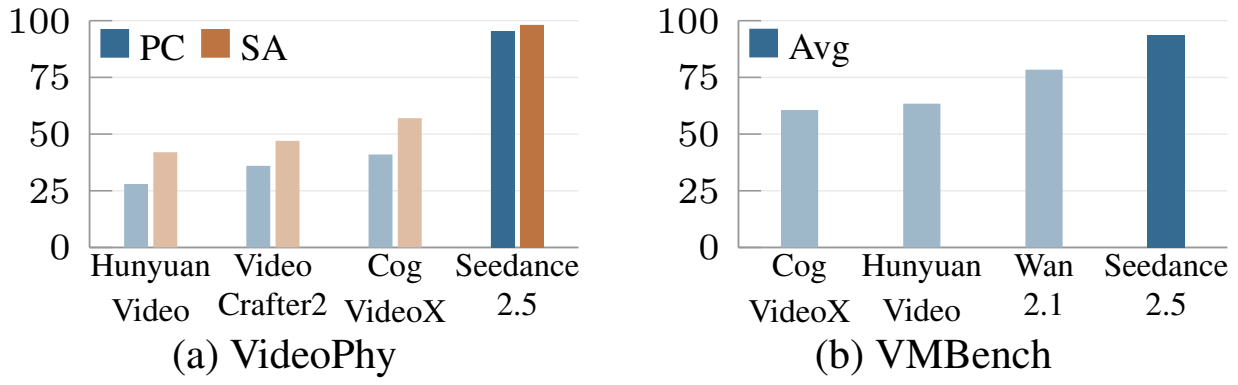
\begin{figure}[t]
    \centering
    \captionsetup{skip=4pt}
    \captionsetup[subfigure]{skip=2pt,font=footnotesize}
    \pgfplotsset{motivation/.style={
        width=0.80\linewidth,height=1.50cm,scale only axis,
        axis lines*=left,axis line style={black!40,line width=0.35pt},
        tick style={black!40,line width=0.3pt},
        xtick style={draw=none},
        ymajorgrids,grid style={black!9,line width=0.25pt},
        tick label style={font=\scriptsize},
        xticklabel style={font=\fontsize{6.2}{7}\selectfont,
            align=center,inner sep=0pt,yshift=-1pt},
        ymin=0,ymax=100,ytick={0,25,50,75,100},
        xmin=-0.5,xmax=3.5,xtick={0,1,2,3},
        enlarge x limits=false,
        legend style={font=\scriptsize,draw=none,fill=none,
            at={(0.02,0.99)},anchor=north west,legend columns=2,
            inner sep=0pt,/tikz/every even column/.append style={column sep=1pt}},
        legend cell align=left,
        clip=false
    }}
    \begin{subfigure}[t]{0.485\columnwidth}
        \centering
        \begin{tikzpicture}
            \begin{axis}[motivation,
                xticklabels={\shortstack{Hunyuan\\Video},
                    \shortstack{Video\\Crafter2},\shortstack{Cog\\VideoX},
                    \shortstack{Seedance\\2.5}}]
                \addplot[ybar,bar width=4.5pt,bar shift=-2.75pt,
                    draw=none,fill=plotblue!48,forget plot]
                    table[x=index,y=pc,col sep=comma]{figures/data/videophy.csv};
                \addplot[ybar,bar width=4.5pt,bar shift=2.75pt,
                    draw=none,fill=plotorange!48,forget plot]
                    table[x=index,y=sa,col sep=comma]{figures/data/videophy.csv};
                \addplot[ybar,bar width=4.5pt,bar shift=-2.75pt,
                    draw=none,fill=plotblue,restrict x to domain=3:3,forget plot]
                    table[x=index,y=pc,col sep=comma]{figures/data/videophy.csv};
                \addplot[ybar,bar width=4.5pt,bar shift=2.75pt,
                    draw=none,fill=plotorange,restrict x to domain=3:3,forget plot]
                    table[x=index,y=sa,col sep=comma]{figures/data/videophy.csv};
                \addlegendimage{legend image code/.code={\fill[plotblue] (0pt,-1pt) rectangle (5pt,4pt);}}
                \addlegendentry{PC}
                \addlegendimage{legend image code/.code={\fill[plotorange] (0pt,-1pt) rectangle (5pt,4pt);}}
                \addlegendentry{SA}
            \end{axis}
        \end{tikzpicture}
        \caption{VideoPhy}
    \end{subfigure}\hfill
    \begin{subfigure}[t]{0.485\columnwidth}
        \centering
        \begin{tikzpicture}
            \begin{axis}[motivation,
                xticklabels={\shortstack{Cog\\VideoX},
                    \shortstack{Hunyuan\\Video},\shortstack{Wan\\2.1},
                    \shortstack{Seedance\\2.5}}]
                \addplot[ybar,bar width=7pt,bar shift=0pt,
                    draw=none,fill=plotblue!48,forget plot]
                    table[x=index,y=avg,col sep=comma]{figures/data/vmbench.csv};
                \addplot[ybar,bar width=7pt,bar shift=0pt,
                    draw=none,fill=plotblue,restrict x to domain=3:3,forget plot]
                    table[x=index,y=avg,col sep=comma]{figures/data/vmbench.csv};
                \addlegendimage{legend image code/.code={\fill[plotblue] (0pt,-1pt) rectangle (5pt,4pt);}}
                \addlegendentry{Avg}
            \end{axis}
        \end{tikzpicture}
        \caption{VMBench}
    \end{subfigure}
    \caption{Performance of video generation models~\cite{kong2024hunyuanvideo,chen2024videocrafter2,yang2024cogvideox,wan2025wan,bytedance2026seedance25} on VideoPhy~\cite{bansal2025videophy} and VMBench~\cite{ling2025vmbench}.}
    \label{fig:saturation}
\end{figure}

Prior studies have developed benchmarks and error diagnosis methods to assess the reliability of generated videos~\cite{bansal2025videophy,ling2025vmbench,zhou2025paibench,chinchure2025spotlight}.
However, many existing evaluations emphasize isolated actions or local interactions, with limited coverage of complex, interconnected events (Fig.~\ref{fig:intro_overview}(a)).
As video generation models advance, these tasks start to show signs of saturation: Seedance-2.5 achieves near-ceiling scores on the metrics shown for VideoPhy~\cite{bansal2025videophy} and VMBench~\cite{ling2025vmbench} (Fig.~\ref{fig:saturation}).
This raises concerns about the sensitivity of these benchmarks to remaining failures in advanced video generation models.
In contrast, videos for practical content production involve diverse scenes, interactions among multiple entities, continuous action sequences, and shot transitions.
Such scenarios require models to maintain plausible entity states, interactions, and causal relationships as events unfold.
These demands introduce more potential points of failure, and generated content may still violate human common sense despite high visual fidelity.
This underscores the urgent need for production-oriented video benchmarks with complex generation prompts, along with a systematic taxonomy that organizes commonsense violations into clearly defined categories.

To this end, we introduce \textbf{ProVIDBench}, a benchmark for fine-grained commonsense violation diagnosis in AI-generated videos under production-oriented scenarios. 
We first establish a generation prompt construction pipeline for four production domains: Film, Advertising, Education, and Animation \& Game.
From a pool of professionally produced videos spanning over 900 hours, we select clips featuring rich physical interactions and real-world knowledge. 
Each selected minute-scale clip serves as a visual reference from which we extract complex production requirements and formulate shot-by-shot prompts specifying actions, events, and camera design.
Each prompt encompasses multiple interconnected events or shots rather than an isolated action.
As shown in Fig.~\ref{fig:taxonomy}, we collect 633 human-annotated issues across four production domains from 180 videos, generated by three state-of-the-art T2V models using 60 prompts.
Our taxonomy defines issues across four dimensions with clear visual criteria and boundaries.

We use ProVIDBench to systematically evaluate how well existing open- and closed-source VLMs diagnose commonsense violations in production-oriented videos.
The results reveal persistent limitations in issue coverage and discrimination, long-range reasoning across shots, and precise temporal localization.
Despite ranking highest on the Intelligence Score~\cite{artificialanalysis2026intelligence}, Claude-Fable-5.2 attains an overall F1 of only 62.6\% of non-expert human performance under direct evaluation settings.
To address these limitations, we develop an evidence-grounded agentic framework, \textbf{ProVIDScope}, that conducts targeted verification of candidate issues through neutral questions on localized clips. 
An iterative refinement agent further revises inconclusive findings and subjects them to repeated verification, yielding more reliable issue descriptions and temporal localization.
With Qwen3.8-Max~\cite{qwen2026qwen38} as its backbone, ProVIDScope achieves the best performance among automated evaluators, reaching 78.5\% and 70.9\% of human performance in issue detection and temporal localization, respectively.

To transfer the diagnostic capabilities of the agentic framework to a compact model for direct issue detection, we construct \textbf{ProVID-Train}, a training dataset of over 3k AI-generated videos annotated by ProVIDScope. 
However, training models to diagnose multiple issues within a video poses a credit assignment challenge.
A trajectory-level reward measures the quality of the predicted issue set but provides insufficient feedback on which individual predictions are correct or unsupported.
To address this challenge, we introduce Global–Local Policy Optimization (\textbf{GLPO}), an issue-aware reinforcement learning (RL) framework.
GLPO combines a global reward for set-level optimization with local rewards that assign credit to individual issues based on category correctness, temporal alignment, and evidence grounding.
Fine-tuning Qwen3.5-9B~\cite{qwen2026qwen35} with GLPO on ProVID-Train yields \textbf{ProVIDCritic-9B}, which outperforms the base model by 25.95 and 6.8 points on ProVIDBench and Spotlight, respectively.

\begin{figure*}[t]
    \centering
    \includegraphics[width=0.95\textwidth]{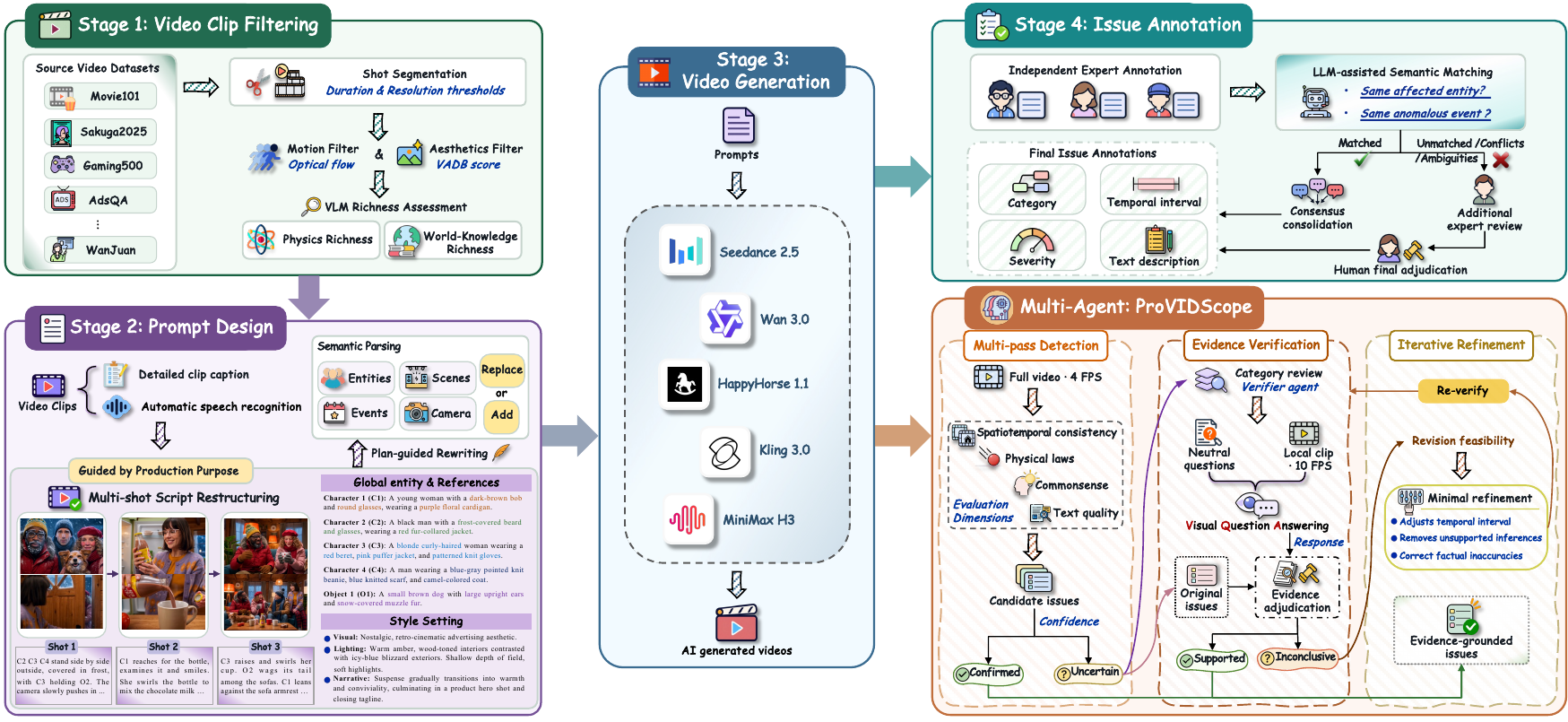}
    \caption{Overview of ProVIDBench, integrating production-oriented video generation with evidence-grounded issue diagnosis.}
    \label{fig:benchmark_construct}
\end{figure*}

In summary, the main contributions are as follows:
\begin{itemize}
    \interlinepenalty=10000 
    \item We introduce \textbf{ProVIDBench}, a benchmark for commonsense violation diagnosis in production-oriented videos with a well-designed taxonomy and fine-grained human annotations.
    \item We develop \textbf{ProVIDScope}, an evidence-grounded agentic framework that improves video diagnosis through targeted verification and iterative refinement.
   \item We propose Global--Local Policy Optimization (\textbf{GLPO}) to distill the diagnostic capabilities into a compact model, addressing credit assignment in multi-issue video diagnosis through set-level rewards and issue-level feedback. 
\end{itemize}

\section{Related Work}
\label{sec:related_work}

\subsection{Evaluation Benchmarks for Video Generation}
\label{sec:related_work:physical_benchmarks}

Video generation benchmarks measure visual quality, temporal consistency, and semantic alignment~\cite{vbenchpp,liu2024evalcrafter,fetv,videobench}, while broader evaluations examine dynamics, compositionality, and visual reasoning~\cite{devil,sun2024t2vcompbench,vbvr}.
As visual fidelity improves, evaluation increasingly emphasizes whether generated events remain physically plausible.
Physical evaluation covers material interactions and real-world actions~\cite{bansal2025videophy,bansal2026videophy2}, adherence to physical principles~\cite{zheng2025vbench2,meng2025phygenbench,gu2026phyworldbench,t2vphysbench,phyground}, and applications involving tool use or physics education~\cite{physvidbench,phyeduvideo}.
Some approaches pursue finer-grained evaluation through spatial artifact localization~\cite{lin2025brokenvideos,geneva}, temporal error localization~\cite{physcore,chinchure2025spotlight}, and rubric-based diagnosis supported by timestamped evidence~\cite{chen2026phyrubric}.
Our ProVIDBench evaluates commonsense violations in generated videos derived from production-oriented, multi-shot prompts, providing a systematic issue taxonomy for fine-grained identification, description, and temporal localization.

\subsection{Video Diagnosis Methods}
\label{sec:related_work:diagnosis}

Improving generated videos requires actionable feedback beyond conventional quality or similarity scores~\cite{fvd,ssim,clipscore}.
Video diagnosis therefore seeks to identify specific failures and ground diagnostic findings in observable evidence.
Existing approaches employ VLMs as video evaluators~\cite{mllmjudge,judgeanything,videobench} or train specialized models using quality and preference annotations~\cite{he2024videoscore,he2025videoscore2,videoalign,mjvideo}.
For physical plausibility assessment, prior works leverage task-specific supervision~\cite{bansal2025videophy,bansal2026videophy2,phyground} or guide VLM reasoning with structured questions, evaluation criteria, and rubrics~\cite{meng2025phygenbench,gu2026phyworldbench,physvidbench,pqsg,chen2026phyrubric}.
Beyond holistic evaluation, spatially localized supervision has been explored for artifact detection~\cite{lin2025brokenvideos,geneva}, while Spotlight investigates sliding-window, sequential, and category-specific agent strategies for fine-grained error diagnosis~\cite{chinchure2025spotlight}.
However, reliably identifying multiple issues in complex, multi-shot videos remains challenging.
To address this, we develop an evidence-grounded agentic framework with issue-targeted verification and train a dedicated critic model for direct, fine-grained video diagnosis.
\section{ProVIDBench}
\label{sec:providbench}
\begin{table*}[t]
    \centering
    \caption{Comparative analysis of existing AI-generated video diagnostic benchmarks. \benchfull~indicates dedicated evaluation, \benchpartial~indicates partial coverage, and \benchnone~indicates no explicit coverage.}
    \label{tab:benchmark_comparison}
    \footnotesize
    \setlength{\tabcolsep}{1.5pt}
    \renewcommand{\arraystretch}{1.2}
    \newcommand{\benchcell}[1]{\begin{tabular}[c]{@{}c@{}}#1\end{tabular}}
    \newcommand{\benchhead}[1]{\textbf{\benchcell{#1}}}
    \newcommand{\benchspan}[1]{\multirow{2}{*}{\benchhead{#1}}}
    \newcommand{\benchrow}{\rule[-2.5pt]{0pt}{10pt}}
    \begin{tabular*}{\textwidth}{@{\extracolsep{\fill}}lccccccccccc@{}}
        \toprule
        \benchspan{Dataset} & \benchspan{Publication} & \benchspan{Splits} & \multicolumn{4}{c}{\textbf{\textit{Evaluation Dimensions}}} & \benchspan{Multi-\\Shot} & \benchspan{Camera\\Motion} & \benchspan{Production-\\Oriented} & \benchspan{Error Interval\\Localization} & \benchspan{Avg. Prompt\\Length} \\
        \cmidrule(lr){4-7}
        & & & \benchcell{Consistency} & \benchcell{Physical} & \benchcell{Commonsense} & \benchcell{Text} & & & & & \\
        \midrule
        \benchrow VBench~\cite{huang2024vbench} & CVPR 2024 & Eval & \benchfull & \benchnone & \benchnone & \benchnone & \benchno & \benchyes & \benchno & \benchno & 7.6 \\
        \benchrow VideoPhy~\cite{bansal2025videophy} & ICLR 2025 & Train, Eval & \benchpartial & \benchfull & \benchnone & \benchnone & \benchno & \benchno & \benchno & \benchno & 7.3 \\
        \benchrow VMBench~\cite{ling2025vmbench} & ICCV 2025 & Eval & \benchfull & \benchpartial & \benchpartial & \benchnone & \benchno & \benchno & \benchno & \benchno & 26.2 \\
        \benchrow PhyGenBench~\cite{meng2025phygenbench} & ICML 2025 & Eval & \benchpartial & \benchfull & \benchnone & \benchnone & \benchno & \benchno & \benchno & \benchno & 18.8 \\
        \benchrow PAI-Bench~\cite{zhou2025paibench} & CVPR 2026 & Eval & \benchfull & \benchfull & \benchfull & \benchnone & \benchno & \benchno & \benchno & \benchno & 186.3 \\
        \benchrow SpotLight~\cite{chinchure2025spotlight} & ECCV 2026 & Eval & \benchfull & \benchfull & \benchpartial & \benchnone & \benchno & \benchno & \benchno & \benchyes & 26.8 \\
        \benchrow Physics-IQ~\cite{motamed2026physicsiq} & WACV 2026 & Eval & \benchpartial & \benchfull & \benchnone & \benchnone & \benchno & \benchno & \benchno & \benchno & 33.9 \\
        \benchrow PhyWorldBench~\cite{gu2026phyworldbench} & ICLR 2026 & Eval & \benchpartial & \benchfull & \benchnone & \benchnone & \benchno & \benchno & \benchno & \benchno & 29.0 \\
        \midrule
        \oursrowbackground{\textwidth}\benchrow\textbf{Ours} & --- & Train, Eval & \benchfull & \benchfull & \benchfull & \benchfull & \benchyes & \benchyes & \benchyes & \benchyes & 1434.0 \\
        \bottomrule
    \end{tabular*}
\end{table*}

\subsection{Dataset Construction}
\label{sec:dataset_construct}

\noindent \textbf{Stage 1: Video Clip Filtering.} 
Firstly, we collect professionally produced videos spanning diverse real-world applications. 
As shown in Fig.~\ref{fig:benchmark_construct}, the source pool comprises multiple large-scale, domain-specific video datasets~\cite{yue2023movie101,long2025adsqa,trojblue_sakugabooru2025,willowvoiceai_gaming500,he2023wanjuan}.
A hierarchical filtering pipeline is employed to construct a pool of candidate video clips.
First, duration and resolution thresholds are imposed to ensure basic eligibility, with long videos segmented into shorter clips using PySceneDetect~\cite{castellano_pyscenedetect}. 
Next, general visual quality is assessed from two complementary perspectives: motion and aesthetics. 
Motion intensity is estimated by aggregating optical flow magnitudes between consecutive frames, excluding clips with negligible or excessively high motion. 
Aesthetic quality is evaluated using the VADB model~\cite{qiao2025vadb}, which predicts a clip-level aesthetic score.
Finally, a VLM independently assesses the richness of physical phenomena and world knowledge in each clip. 

\begin{figure}[t]
    \centering
    \includegraphics[width=0.98\columnwidth]{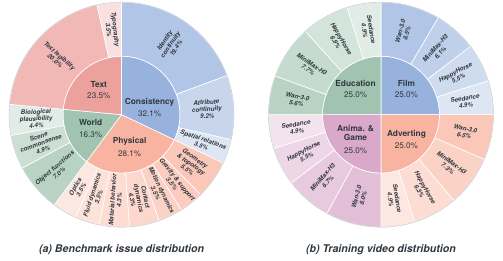}
    \caption{Distribution analysis of the ProVIDBench dataset.}
    \label{fig:taxonomy}
\end{figure}

\begin{figure*}[t]
    \centering
    \includegraphics[width=0.95\textwidth]{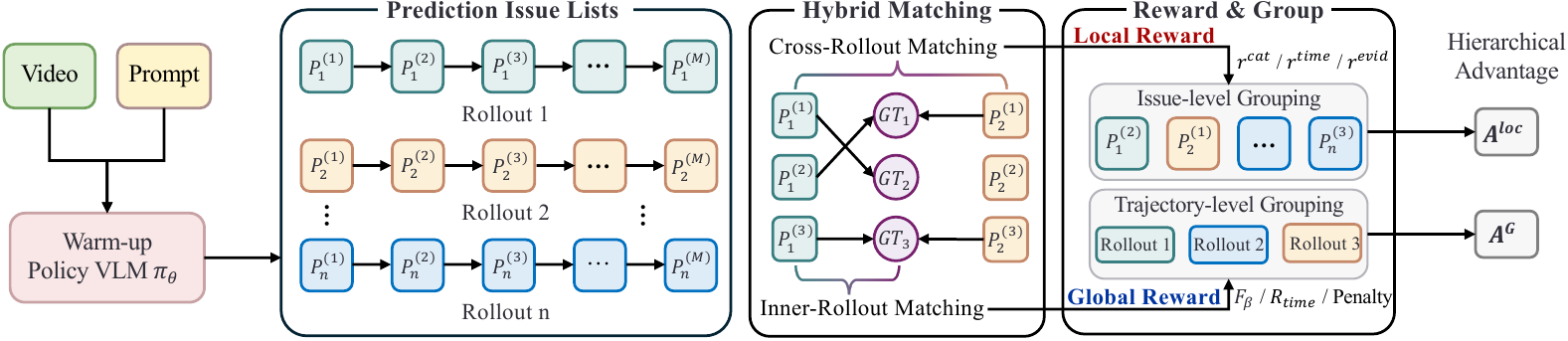}
    \caption{Overview of Global-Local Policy Optimization (GLPO).}
    \label{fig:glpo}
\end{figure*}

\noindent \textbf{Stage 2: Prompt Design.}
Each source clip is first converted into a visual description covering scene settings, subject appearances, actions, event progression, shot composition, and visual style. 
For educational clips, ASR additionally extracts narration to capture conceptual relationships and reasoning processes, which are translated into visually realizable content.
Guided by production purpose, the description is restructured into a multi-shot script rather than reproduced shot by shot, preserving core semantics while consolidating redundant content into a coherent narrative with natural development, demonstrations, and closure. 
Each shot specifies composition, scale, subject actions, spatial relationships, and transitions. Global entity definitions and identity references maintain cross-shot consistency in subject appearance, object states, and scene configuration. 
Camera viewpoints and movements are coordinated with subject actions to clarify spatial relationships and reinforce narrative emphasis.
To enrich creative diversity, each draft is parsed into four dimensions: Entities, Events, Scenes, and Camera. 
An \textit{Add} or \textit{Replace} operation is randomly assigned to each dimension to form an explicit editing plan. 
The parsed structure and editing plan jointly guide prompt regeneration, ensuring globally coherent local modifications. 
By decoupling semantic parsing, edit selection, and text generation, the process specifies modification targets and enables controlled compositional expansion. 
This yields 1,838 prompts, including 60 for evaluation and 1,778 for training video generation.

\noindent \textbf{Stage 3: Video Generation.} Videos in the test set are generated using three top-tier models widely adopted in content production workflows: Seedance 2.5~\cite{bytedance2026seedance25}, Wan 3.0~\cite{wan2026wan30}, and HappyHorse 1.1~\cite{alibabacloud2026models}. 
For the training set, we additionally incorporate an open-source model, MiniMax H3~\cite{minimax2026h3}, to broaden the diversity of training samples.

\noindent \textbf{Stage 4: Issue Annotation.} Multiple human experts independently annotate each video in the test set, recording each issue's temporal interval, category, severity, and text description.
To reconcile annotations across experts, an LLM matches candidate annotations based on the affected entity and anomalous event, determining whether different descriptions refer to the same underlying issue.
Annotations matched across experts are consolidated into a single issue. 
Unmatched annotations, along with cases involving factual conflicts or content ambiguities, are referred to an additional expert, who reviews the original video and makes the final determination.
The LLM serves exclusively for annotation alignment, while final adjudication of disputed cases remains with human experts.

\subsection{Dataset Analysis}
\label{sec:dataset_analysis}
As shown in Fig.~\ref{fig:taxonomy}, we provide an analysis of ProVIDBench, focusing on (i) the composition of human-annotated issues and (ii) the distribution of ProVID-Train.
Spatiotemporal consistency and physical plausibility dominate the issue distribution.
Their combined prevalence of 60.2\% highlights the persistent challenges of maintaining entity continuity and physically coherent interactions.
At the subcategory level, text legibility and identity continuity are the most frequent issue types.
ProVID-Train is evenly distributed across four production domains.
This balanced composition offers broad supervision across generation models while reducing potential domain bias.

\section{Method}
\label{sec:method}

\subsection{Evidence-Grounded Video Diagnosis}
\label{sec:providscope}

To address the challenges of detecting issues in generated videos on ProVIDBench, we propose ProVIDScope, an evidence-driven, multi-agent framework. 
Our diagnostic pipeline follows a coarse-to-fine strategy, beginning with category-specific detection of the full video to maximize candidate issue discovery. 
Supporting visual evidence is then examined within temporally localized clips, followed by iterative refinement of uncertain issues.

\noindent \textbf{Multi-Pass Detection.} To identify candidate issues, the detection agent samples the full video at 4 FPS and performs four independent passes covering spatiotemporal consistency, physical plausibility, world knowledge, and text quality. 
In each pass, it relies exclusively on the corresponding category definitions while considering the full temporal context of the video.
The agent records each candidate issue in a structured format comprising its category, temporal interval, text description, and evidence status.
Issues supported by sufficient visual evidence are marked as confirmed, whereas those showing concrete anomalies but lacking decisive evidence due to sparse frame sampling, occlusion, or viewpoint limitations are marked as uncertain. 
For uncertain issues, the agent retains observed facts as informative cues without inferring events in unsampled frames.

\noindent \textbf{Targeted Evidence Verification.} After aggregating candidates across passes, the verification agent reviews their categories and assesses evidence for uncertain issues. 
For category review, it jointly examines all candidates for each video against the complete category and dimension definitions. 
Based on the anomalous facts, it reconciles descriptions of the same event across passes and assigns each issue to the category that best captures the violation's root cause.

For uncertain issues, the verification agent formulates a minimal set of neutral questions targeting the visual facts needed for check. 
Each question probes a single observable aspect, including entity identity, attributes and structure, actions and interactions, state transitions, spatiotemporal relations, or visible text and layout. 
A clip centered on the issue interval, with sufficient surrounding context, is extracted and resampled at 10 FPS for localized VQA. 
To mitigate confirmation bias, the VQA module does not receive the original issue description. 
The verification agent then assesses each issue against the VQA responses and assigns an evidential status according to the degree of support.

\noindent \textbf{Iterative Issue Refinement.} For issues that remain inconclusive, a refinement agent assesses whether minimal revisions can produce an issue fully supported by the local clip and VQA responses.
When possible, the refinement agent removes unsupported inferences, corrects factual inaccuracies, and narrows the temporal interval or adjusts the severity if necessary.
The revised issue is then resubmitted for targeted verification, with neutral VQA questions regenerated from the updated description, performing another round of adjudication.

\subsection{Training}
For efficient diagnosis, we distill ProVIDScope's capabilities into a student model via supervised fine-tuning (SFT) on ProVID-Train, followed by our proposed Global–Local Policy Optimization (GLPO). 
Specifically, GLPO employs hierarchical rewards at the video and issue levels to enable finer-grained credit assignment.
For a generated video \(v\), we define the ground-truth (GT) issue set and the predicted issue set from the \(k\)-th sampled trajectory as:
\[
\mathcal{G}_v=\{g_i\}_{i=1}^{N_v},\qquad
\mathcal{P}_{v,k}=\{p_{v,k,j}\}_{j=1}^{M_{v,k}},
\]
where \(N_v\) and \(M_{v,k}\) denote the numbers of GT issues and predicted issues, respectively. 
We first identify candidate GT–prediction pairs with overlapping temporal intervals, then an LLM-based judger determines whether each candidate pair refers to the same underlying anomalous event:
\[
\mathcal{C}_{v,k}
=
\{(i,j)\mid \operatorname{tIoU}(g_i,p_{v,k,j})>0\},
\]
\[
\sigma_{v,k}^{*}=\arg\max_{\sigma} \sum_{i=1}^{N_v} \mathbb{I}[(i,j)\in\mathcal{C}_{v,k}] \cdot \mathbb{I}\left[\operatorname{Semantic}(i,j)\right].
\]
\subsubsection{Trajectory-Level Global Reward}
\noindent \textbf{Temporal Localization Reward.} Given a matched pair of a ground-truth issue interval $[s_i,e_i]$ and a predicted interval $[\hat{s}_j,\hat{e}_j]$, we define the temporal boundary error as:
\[
\Delta_{ij} =
|s_i-\hat s_j|
+
|e_i-\hat e_j|.
\]
The temporal localization reward is formulated as:
\[
\phi_{ij}=
\underbrace{
\frac{1}{1+\eta}\operatorname{tIoU}(g_i,p_{v,k,j})
}_{\text{Interval Overlap}}
+
\underbrace{
\frac{\eta}{1+\eta}\exp\left(-\frac{\Delta_{ij}}{\tau}\right)
}_{\text{Boundary Alignment}}.
\]
The parameter $\eta$ balances importance, with larger values emphasizing boundary accuracy and smaller values favoring overall interval overlap.

\noindent \textbf{$F_\beta$-Score Reward.} Based on the matching results, we calculate precision (P) and recall (R) and combine them using the $F_\beta$ score to balance the two:
\[
F_\beta=
\frac{(1+\beta^2)PR}
{\beta^2P+R}.
\]
A larger \(\beta\) (\(\beta>1\)) places greater emphasis on recall, whereas a smaller \(\beta\) (\(0<\beta<1\)) favors precision.

\noindent \textbf{Penalty for Missed and Duplicate Detections.} To impose more targeted control over missed and redundant detections, we introduce two separately weighted penalty terms:
\[
L_{\mathrm{miss}}=\frac{N_{FN}}{\max(1,N_v)}
\qquad
L_{\mathrm{dup}}=\frac{N_{\mathrm{dup}}}{\max(1,M_{v,k})},
\]
where $N_{FN}$ denotes the number of missed ground-truth issues, and $N_{\mathrm{dup}}$ denotes the number of duplicate predictions.
Then, the overall video-level reward is defined as:
\[
R_{Global}
=
F_{\beta}
+
R_{\mathrm{time}}
-
 L_{\mathrm{miss}}
-
 L_{\mathrm{dup}}
\]

\subsubsection{Issue-Level Local Reward}
For a given video, a rollout with a low global reward may still contain high-quality individual issue predictions. 
To provide more localized feedback and enable finer-grained credit assignment, we compute issue-level advantages across rollouts by comparing predictions matched to the same GT issue.
\[
r_{ij}^{\mathrm{loc}}
=
r_{v,k,ij}^{\mathrm{cat}}
+
r_{v,k,ij}^{\mathrm{time}}
+
r_{v,k,ij}^{\mathrm{evid}},
\]
where $r^{\mathrm{cat}}$, $r^{\mathrm{time}}$, and $r^{\mathrm{evid}}$ denote the category, temporal localization, and evidence quality rewards, respectively, with $\lambda_c+\lambda_t+\lambda_e=1$.
Specifically, $r^{\mathrm{cat}}$ provides credit for correct predictions at both the primary category and subcategory levels. 
$r^{\mathrm{time}}$ follows the same formulation as the global temporal localization reward. 
$r^{\mathrm{evid}}$ is assessed by a VLM along three dimensions: visual factual grounding, verifiability of the issue description, and consistency between the evidence and the predicted conclusion.

We perform group-relative comparisons~\cite{shao2024deepseekmath} across rollouts for predictions matched to the same GT issue. Specifically, for each GT issue matched by more than one predicted TP issue, we compute the local advantages of its corresponding predictions based on their local rewards.
\[
A_{v,k,t}
=
A_{v,k}^{G}
+
\alpha_L
\sum_{i=1}^{M_{v,k}}
\frac{
\mathbf{1}[t\in S_{v,k,i}]
}{
|S_{v,k,i}|
}
A_{v,k,i}^{\mathrm{loc}}
\]

\section{Experiments}
\label{sec:experiments}

\begin{table*}[t]
    \centering
    \caption{\textbf{Quantitative comparison on the ProVIDBench benchmark.} ``Anima.'' represents the domain of animation.}
    \label{tab:evaluators_by_purpose}
    \begingroup
    \fontsize{8.5}{10.5}\selectfont
    \setlength{\tabcolsep}{0.5pt}
    \renewcommand{\arraystretch}{1.3}
    \definecolor{purposeRule}{gray}{0.5}
    \newcommand{\purposeSeparator}{{\color{purposeRule}\vrule width 0.4pt}}
    \newcommand{\purposeSummaryGap}{4pt}
    \newcommand{\purposehead}[2]{\textcolor{#1}{\textbf{#2}}}
    \newcommand{\purposemetric}[1]{\mbox{\fontsize{8}{9.5}\selectfont\bfseries\boldmath #1}}

    \newlength{\purposeDomainColumnWidth}
    \settowidth{\purposeDomainColumnWidth}{\textbf{Anima. \& Game}}
    \setlength{\purposeDomainColumnWidth}{\dimexpr(\purposeDomainColumnWidth-2\tabcolsep)/2\relax}
    \newcolumntype{D}{>{\centering\arraybackslash}p{\purposeDomainColumnWidth}}
    \newcolumntype{Z}[1]{>{\hsize=#1\hsize\linewidth=\hsize\centering\arraybackslash}X}
    \newcolumntype{S}{Z{1.00}Z{0.80}}
    \newcolumntype{O}{Z{1.00}Z{1.45}Z{0.95}Z{0.80}}
    \newcommand{\purposedomainmetrics}{\purposemetric{m-tIoU} & \purposemetric{$F_1$}}
    \newcommand{\purposesalientmetrics}{\purposedomainmetrics}
    \newcommand{\purposeoverallmetrics}{\purposemetric{m-tIoU} & \purposemetric{Precision} & \purposemetric{Recall} & \purposemetric{$F_1$}}

    \begin{tabularx}{\textwidth}{@{}l!{\purposeSeparator}*{4}{DD!{\purposeSeparator}}S@{\hspace{\purposeSummaryGap}}O@{}}
        \toprule
        \multirow{2}{*}{\textbf{Method}}
        & \multicolumn{2}{c!{\purposeSeparator}}{\purposehead{purposeFilm}{Film}}
        & \multicolumn{2}{c!{\purposeSeparator}}{\purposehead{purposeAdvertising}{Advertising}}
        & \multicolumn{2}{c!{\purposeSeparator}}{\purposehead{purposeEducation}{Education}}
        & \multicolumn{2}{c!{\purposeSeparator}}{\purposehead{purposeAnimation}{Anima. \& Game}}
        & \multicolumn{2}{c@{\hspace{\purposeSummaryGap}}}{\textbf{\textit{Salient}}}
        & \multicolumn{4}{c@{}}{\textbf{\textit{Overall}}} \\
        \cmidrule(lr){2-3}\cmidrule(lr){4-5}\cmidrule(lr){6-7}\cmidrule(lr){8-9}\cmidrule(lr){10-11}\cmidrule(lr){12-15}
        & \purposedomainmetrics & \purposedomainmetrics & \purposedomainmetrics & \purposedomainmetrics & \purposesalientmetrics & \purposeoverallmetrics \\
        \midrule

        \multicolumn{15}{@{}l}{\textit{Closed-source VLMs}} \\
        Qwen3.8-Max & 7.62 & 17.82 & 21.20 & 40.89 & 15.50 & 35.34 & 7.38 & 18.01 & 15.95 & 32.67 & 13.32 & 44.13 & 21.96 & 29.32 \\
        GPT-5.6-Sol & 11.06 & 20.75 & 29.27 & 46.59 & 20.75 & 36.57 & 9.34 & 26.55 & 22.23 & 37.66 & 18.14 & 47.16 & 26.22 & 33.71 \\
        Claude-Fable-5.2 & 17.96 & 33.03 & 31.83 & 48.22 & 42.59 & 49.82 & 16.32 & 32.17 & 33.71 & 43.20 & 27.93 & 35.87 & 48.23 & 41.14 \\
        Gemini-4-Argon & 24.96 & 36.43 & 45.63 & 55.68 & 38.84 & \textbf{57.41} & 20.23 & 36.36 & 39.46 & 50.69 & 33.12 & 48.28 & 46.45 & 47.34 \\
        \midrule
        \multicolumn{15}{@{}l}{\textit{Open-source VLMs}} \\
        InternVL3.5-38B & 3.77 & 12.24 & 1.04 & 2.26 & 1.21 & 5.46 & 3.32 & 12.04 & 2.93 & 10.49 & 2.24 & 23.02 & 5.06 & 8.29 \\
        Kimi-K3.1-Pro & 4.91 & 9.76 & 15.61 & 33.94 & 14.99 & 32.46 & 2.37 & 9.47 & 12.31 & 27.59 & 9.90 & 61.64 & 14.22 & 23.11 \\
        Qwen3.8-27B & 7.27 & 14.91 & 18.72 & 32.00 & 13.88 & 26.67 & 5.84 & 18.50 & 14.55 & 26.01 & 11.78 & 34.25 & 17.69 & 23.33 \\
        Qwen3.5-9B & 8.80 & 10.75 & 17.42 & 21.26 & 10.70 & 17.47 & 5.93 & 11.94 & 13.24 & 16.25 & 10.94 & 14.50 & 16.43 & 15.41 \\
        \oursrowbackground{\textwidth}\textbf{ProVIDCritic-9B (Ours)} & 24.62 & 35.06 & 35.53 & 50.88 & 28.49 & 44.38 & 21.25 & 34.27 & 33.51 & 44.01 & 27.79 & 40.58 & 42.18 & 41.36 \\
        \midrule
        \multicolumn{15}{@{}l}{\textit{Agentic Evaluators}} \\
        WorldModelEval~\cite{li2025worldmodelbench} & 4.69 & 16.67 & 15.64 & 35.19 & 12.50 & 28.57 & 4.12 & 10.71 & 11.93 & 28.25 & 9.59 & 70.54 & 14.38 & 23.88 \\
        AVP~\cite{wang2026activevideoperception} & 6.28 & 15.64 & 21.52 & 40.30 & 19.59 & 37.69 & 3.60 & 11.46 & 16.09 & 32.04 & 13.32 & 48.66 & 20.06 & 28.41 \\
        Spotlight~\cite{chinchure2025spotlight} & 24.74 & 26.79 & 26.52 & 28.61 & 22.09 & 27.34 & 25.81 & 31.73 & 26.58 & 26.92 & 24.75 & 23.89 & 35.86 & 28.68 \\
        \oursrowbackground{\textwidth}\textbf{ProVIDScope (Ours)} & \textbf{41.46} & \textbf{48.10} & \textbf{50.61} & \textbf{57.30} & \textbf{46.03} & 56.12 & \textbf{34.88} & \textbf{43.96} & \textbf{52.12} & \textbf{54.95} & \textbf{43.60} & \textbf{49.01} & \textbf{54.50} & \textbf{51.61} \\
        \midrule
        Human (Non-expert) & 53.34 & 55.00 & 65.10 & 71.12 & 68.55 & 77.84 & 57.34 & 53.63 & 62.46 & 63.25 & 61.52 & 69.69 & 62.24 & 65.75 \\
        \bottomrule
    \end{tabularx}
    \endgroup
\end{table*}

\begin{table}[t]
    \centering
    \caption{Results on the Spotlight~\cite{chinchure2025spotlight} benchmark.}
    \label{tab:spotlight}
    \begingroup
    \fontsize{8.5}{10.5}\selectfont
    \setlength{\tabcolsep}{1pt}
    \renewcommand{\arraystretch}{1.2}
    \definecolor{spotlightRule}{gray}{0.5}
    \newcommand{\spotlightSeparator}{{\color{spotlightRule}\vrule width 0.4pt}}
    \begin{tabular*}{\columnwidth}{@{\extracolsep{\fill}}lc!{\spotlightSeparator}cc!{\spotlightSeparator}cc@{}}
        \toprule
        \multirow{2}{*}{\textbf{Method}} & \multirow{2}{*}{\textbf{Type}}
        & \multicolumn{2}{c!{\spotlightSeparator}}{\textbf{\textit{S+P}} $\uparrow$}
        & \multicolumn{2}{c@{}}{\textbf{\textit{Recall}} $\uparrow$} \\
        \cmidrule(lr){3-4}\cmidrule(lr){5-6}
        & & $M$ & $M^{\%}$ & $M$ & $M^{\%}$ \\
        \midrule
        Qwen3-8B & Zero-Shot & 0.148 & 8.0\% & \textbf{0.903} & \textbf{73.1\%} \\
        Gemini 2.5 Pro & Zero-Shot & 0.250 & 12.6\% & 0.836 & 68.4\% \\
        Qwen3-8B & Multi-Agent & 0.254 & 13.3\% & 0.767 & 61.7\% \\
        \midrule
        \textbf{ProVIDScope (Qwen3-8B)} & Multi-Agent & 0.282 & 13.8\% & 0.792 & 64.5\% \\
        \textbf{ProVIDCritic-9B} & Post-trained & \textbf{0.322} & \textbf{17.4}\% & 0.827 & 66.9\% \\
        \bottomrule
    \end{tabular*}
    \endgroup
\end{table}

\subsection{Experimental Setup}

\noindent \textbf{Benchmark Details.} Experiments are primarily conducted on the newly proposed ProVIDBench benchmark.
The evaluation benchmark comprises four distinct production domains (Film, Advertising, Education, Animation \& Game).
Each domain contains 15 generation prompts and 45 corresponding videos, with a total duration of 1.19 hours and 633 manually annotated issues.
To facilitate difficulty-aware evaluation, manually annotated issues are divided into salient and subtle cases based on their visual conspicuity.
We further construct a training set spanning over 17.8 hours of video across the same four domains, comprising 3,124 videos.
The training and evaluation sets are strictly disjoint at the prompt-source level. 
Annotations of the training set are automatically generated by ProVIDScope and used for post-training models.

\noindent \textbf{Implementation Details.}
Built on Qwen3.5-9B~\cite{qwen2026qwen35}, we develop ProVIDCritic-9B for AI-generated video diagnosis.
For SFT, the model is trained on the full training set for 3 epochs with a global batch size of 16.
GLPO then runs for 100 steps on a 1,000-video subset, with 16 videos per batch and 4 trajectories per video.
Both stages use AdamW~\cite{loshchilov2019adamw}, with learning rates of $5\times10^{-6}$ and $1\times10^{-6}$ and weight decays of 0.1 and 0.01 for SFT and GLPO, respectively.
We set the local advantage coefficient $\alpha_L$ to 16 and the KL regularization coefficient to 0.01.
We set $\eta=1$ to give equal weight to interval overlap and boundary alignment.

\noindent \textbf{Evaluation Protocol.} The evaluation of ProVIDBench centers on two key aspects:
(1) the semantic correctness of issue descriptions and (2) the accuracy of temporal localization. 
Accordingly, we adopt LLM-judge scores and mean temporal intersection over union (m-tIoU) as evaluation metrics.
Specifically, we first identify candidate prediction–GT pairs with overlapping temporal intervals and employ Qwen3.7-Plus~\cite{alibabacloud2026models} as an LLM judge to determine whether their issue descriptions refer to the same underlying anomaly. 
We compute m-tIoU by averaging temporal IoU over all GT issues, assigning zero to unmatched GTs.

\noindent \textbf{Baselines.} Baseline methods are grouped into two categories: (1) \textbf{Direct evaluation} and (2) \textbf{Agentic evaluation}. 
Direct evaluation includes state-of-the-art open-source and closed-source VLMs, each prompted once to generate issue descriptions and their corresponding temporal intervals.
For agentic evaluation, we compare against representative agentic evaluation frameworks~\cite{li2025worldmodelbench,wang2026activevideoperception,chinchure2025spotlight}. 
To ensure a fair comparison across diagnostic strategies, all agentic methods are implemented under Qwen3.8 Max~\cite{qwen2026qwen38} backbone.

\addvspace{8pt}
\subsection{Main Results}
\label{sec:eval_results}
Tab.~\ref{tab:evaluators_by_purpose} and Tab.~\ref{tab:spotlight} present the quantitative comparison on ProVIDBench and Spotlight. The results reveal four key observations.

\smallskip
\noindent \textbf{(1)} \textit{Gemini-4-Argon achieves the strongest performance under direct evaluation.}
It attains an overall F1 of 47.34, surpassing Claude-Fable-5.2 at 41.14, and an m-tIoU of 33.12, exceeding GPT-5.6-Sol at 18.14. 
Closed-source VLMs generally outperform open-source counterparts but exhibit distinct precision recall trade-offs. GPT-5.6-Sol produces only 352 predictions with a recall of 26.22, indicating conservative detection, whereas Fable-5.2 favors \mbox{recall over precision.}

\begingroup
\setlength{\dbltextfloatsep}{12pt plus 1pt minus 2pt}
\begin{figure*}[t]
    \centering
    \includegraphics[width=\textwidth]{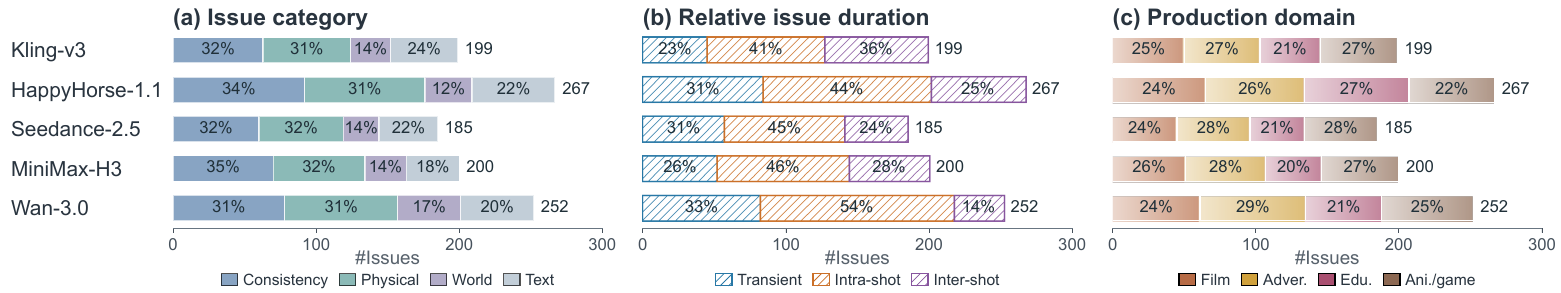}
    \caption{Distributions of detected issues across category, duration and the production domain.}
    \label{fig:generator_issue_distributions}
\end{figure*}

\interlinepenalty=10000
\smallskip
\noindent \textbf{(2)} \textit{ProVIDScope substantially improves issue detection and temporal localization.}
Under the same Qwen3.8-Max backbone, ProVIDScope achieves an overall F1 of 51.61, outperforming Spotlight at 28.68. 
Its recall reaches 54.50, while its m-tIoU of 43.60 approaches the human baseline of 61.52, corresponding to 87.6\% and 70.9\% of human performance, respectively.

\noindent \textbf{(3)} \textit{ProVIDCritic-9B approaches leading closed-source models under direct evaluation.}
ProVIDCritic-9B achieves an overall F1 of 41.36, improving upon Qwen3.5-9B by 25.95 percentage points and narrowing the gap to Gemini-4-Argon to 5.98 points. 
Its m-tIoU also increases from 10.94 to 27.79, demonstrating consistent improvements in detection and localization.

\noindent \textbf{(4)} \textit{Our approach generalizes effectively to existing benchmarks.}
On Spotlight, ProVIDScope with Qwen3-8B achieves an S+P score of 0.282, outperforming the multi-agent baseline. 
ProVIDCritic-9B further improves the S+P score to 0.322, demonstrating broad applicability.
\par
\endgroup

\begin{table}[t]
    \centering
    \caption{Ablation study on the design of the GLPO.}
    \label{tab:glpo_ablation}
    \begingroup
    \fontsize{8.5}{10.5}\selectfont
    \setlength{\tabcolsep}{2pt}
    \renewcommand{\arraystretch}{1.2}
    \definecolor{glpoRule}{gray}{0.5}
    \newcommand{\glpoSeparator}{{\color{glpoRule}\vrule width 0.4pt}}
    \newcommand{\glpoMetric}[1]{\mbox{\fontsize{8}{9.5}\selectfont\bfseries\boldmath #1}}
    \newcolumntype{G}{>{\centering\arraybackslash}X}
    \begin{tabularx}{\columnwidth}{@{}l!{\glpoSeparator}GG@{\hspace{4pt}}GG@{}}
        \toprule
        \multirow{2}{*}{\textbf{Variant}}
        & \multicolumn{2}{c@{\hspace{4pt}}}{\textbf{\textit{Salient}}}
        & \multicolumn{2}{c@{}}{\textbf{\textit{Overall}}} \\
        \cmidrule(lr){2-3}\cmidrule(lr){4-5}
        & \glpoMetric{m-tIoU} & \glpoMetric{$F_1$}
        & \glpoMetric{m-tIoU} & \glpoMetric{$F_1$} \\
        \midrule
        Qwen3.5-9B (SFT) & 26.99 & 37.50 & 22.45 & 36.66 \\
        \oursrowbackground{\columnwidth}\textbf{ProVIDCritic-9B (Ours)} & \textbf{33.51} & \textbf{44.01} & \textbf{27.79} & \textbf{41.36} \\
        \midrule
        \multicolumn{5}{@{}l}{\textit{Reward Design}} \\
        w/o $R_{\mathrm{time}}$ & 28.59 & 43.53 & 24.14 & 40.81 \\
        w/o $L_{\mathrm{miss}}$ \& $L_{\mathrm{dup}}$ & 32.26 & 43.39 & 27.13 & 40.38 \\
        \midrule
        \multicolumn{5}{@{}l}{\textit{Credit Assignment}} \\
        Global Reward only & 30.95 & 42.16 & 25.65 & 39.52 \\
        Local Reward only & 32.03 & 39.97 & 26.48 & 38.65 \\
        \bottomrule
    \end{tabularx}
    \endgroup
\end{table}

\subsection{Ablations and Analysis}
\noindent \textbf{Analysis of GLPO.} To validate the design of GLPO, we ablate its reward components and credit assignment strategy, revealing two key insights.
First, removing the temporal reward causes the largest degradation in m-tIoU, whereas removing the missed and duplicate penalties leads to a greater drop in F1. 
This confirms their distinct roles in optimizing temporal alignment and detection quality.
Second, both global and local rewards independently improve F1 over SFT, but exhibit different optimization preferences. 
Global reward yields larger F1 gains, while local reward achieves stronger m-tIoU improvements. 
Combining the two consistently delivers the best performance across all metrics, highlighting their complementarity in balancing set-level and issue-level diagnostic quality.

\noindent \textbf{Issue Distribution Across Generators.} ProVIDScope identifies 1,103 issues across five state-of-the-art video generators. 
For issue category, spatiotemporal consistency and physical plausibility dominate across all models, jointly accounting for 62–67\% of detected issues.
Notably, Wan-3.0 exhibits the highest number of world knowledge issues, while HappyHorse-1.1 produces the most text quality issues.
Regarding temporal extent, intra-shot issues constitute the largest proportion, ranging from 41\% to 54\%. 
This suggests that maintaining object interactions, state transitions, and motion dynamics within a shot remains a major challenge.
Across production domains, advertising, animation and game generally exhibit slightly higher proportions, which indicates the greater demands of these domains on visual presentation and stylized content.

\begin{figure}[t]
    \captionsetup{skip=5pt}
    \centering
    \includegraphics[width=0.98\linewidth]{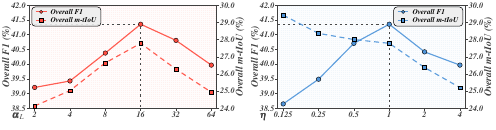}
    \caption{Sensitivity to $\alpha_L$ (left) and $\eta$ (right).}
    \label{fig:parameter_sensitivity}
\end{figure}

\begin{figure*}[t]
    \centering
    \captionsetup{skip=5pt}
    \includegraphics[width=\textwidth]{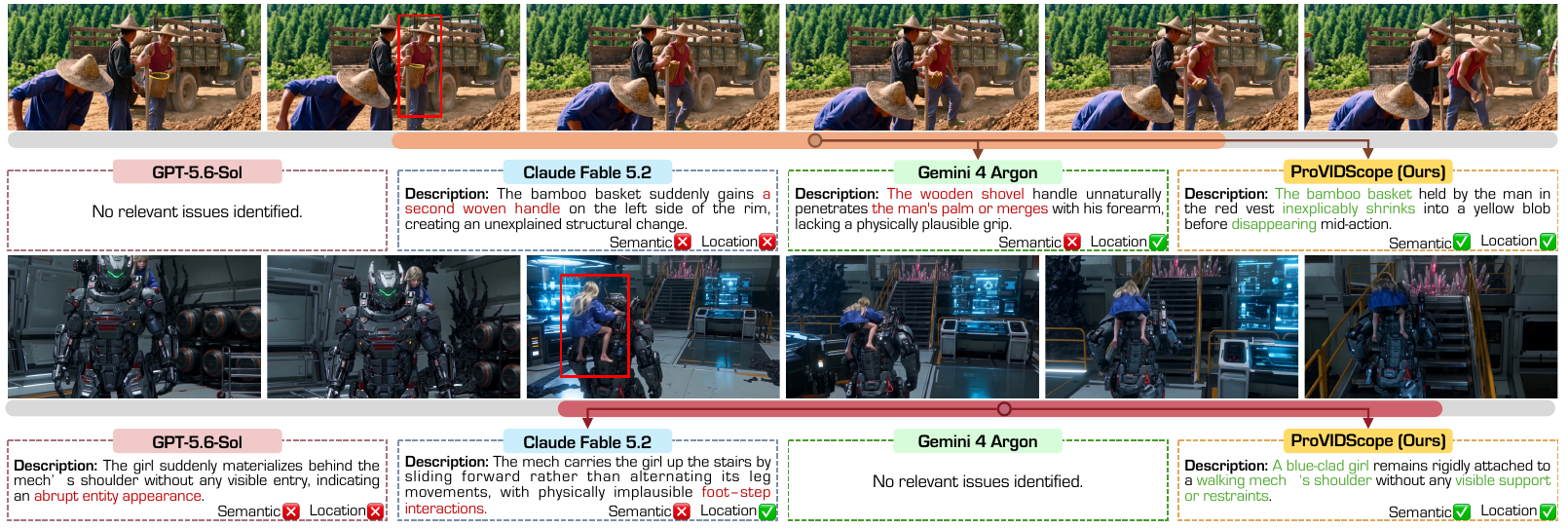}
    \caption{Qualitative comparison of issue diagnosis.}
    \label{fig:qualitative_results}
\end{figure*}

\noindent \textbf{Sensitivity to Reward Hyperparameters.} We examine the effects of the local advantage coefficient, $\alpha_L$, and temporal reward parameter, $\eta$.
Increasing $\alpha_L$ consistently improves both overall F1 and m-tIoU, peaking at $\alpha_L=16$. This indicates that insufficient local supervision limits gains from issue-level feedback, whereas excessive emphasis on matched issue predictions can compromise global detection quality.
The effect of $\eta$ presents a different trade-off: overall m-tIoU steadily decreases, while F1 first increases and then declines, peaking at $\eta=1$. At low $\eta$, the reward favors interval overlap and may undervalue semantically correct predictions with imperfect temporal boundaries. Conversely, $\eta>1$ overemphasizes boundary alignment, potentially favoring predictions with insufficient interval overlap and reducing detection quality.
We therefore set $\alpha_L=16$ and $\eta=1$ as defaults for the main results.

\subsection{Qualitative Results}
Fig.~\ref{fig:qualitative_results} further highlights the diagnostic advantages of ProVIDScope.
Existing baselines struggle to identify and characterize physical inconsistencies, often overlooking genuine anomalies or producing semantically misleading interpretations, while also compromising temporal localization.
By grounding in visual evidence, ProVIDScope provides more accurate and coherent diagnoses while maintaining precise temporal localization.

\begingroup
\frenchspacing
\section{Conclusion}
\label{sec:conclusion}

We introduced ProVIDBench, a production-oriented benchmark for fine-grained diagnosis of commonsense violations in AI-generated videos.
To support reliable diagnosis, we developed ProVIDScope, an agentic framework that examines visual evidence in short clips to verify candidate issues and determine when they occur.
To train \mbox{ProVIDCritic-9B}, we proposed Global-Local Policy Optimization (GLPO), which combines trajectory-level rewards with issue-specific credit assignment.
Experiments on ProVIDBench show that both ProVIDScope and \mbox{ProVIDCritic-9B} improve issue detection and temporal localization.

\section*{Author Contributions}
\mbox{S.~Lin} conducted the experiments and led the writing of the manuscript during his internship at \mbox{Alibaba Group.}
\mbox{Y.~Wanyan} developed the central idea of the study and wrote parts of the manuscript.
\mbox{S.~Zhao} and \mbox{S.~Lu} participated in discussions about the experiments.
\mbox{W.~Hu} and \mbox{Q.-G.~Chen} reviewed the manuscript and suggested revisions.
\mbox{Z.~Xu} and \mbox{W.~Luo} coordinated access to the computing resources used in the experiments.
\mbox{J.~Gao} supervised the study, guiding problem formulation, experimental design, and \mbox{interpretation of the results.}
\par
\endgroup

\section*{LLM Usage Statement}
OpenAI Codex and GPT were used to assist with manuscript preparation, reference organization, code development, and LaTeX formatting.
GPT image generation was used only to create icons in the figures.
In the research pipeline, Qwen3.8-Max supported video filtering, prompt construction, automated diagnosis, and training-data annotation, while Qwen3.7-Plus supported semantic matching for evaluation.
Seedance 2.5, Wan 3.0, HappyHorse 1.1, and MiniMax H3 were used for video generation, as described in the main text.
Benchmark annotations were independently produced by human experts, with Qwen3.8-Max used solely to align their annotations and experts retaining final adjudication authority.
All AI-assisted outputs were manually reviewed and verified by the authors, who take full responsibility for the \mbox{manuscript and reported results.}\looseness=1

{\small
  \flushbottom
  \setlength{\bibsep}{3pt plus 2pt minus 0.5pt}
  \interlinepenalty=10000
  \hyphenation{Recommended}
  \bibliographystyle{ieeenat_fullname_compact}
  \bibliography{main}
}

\end{document}